\documentclass{article}

\usepackage{microtype}
\usepackage{graphicx}
\usepackage{subcaption}
\usepackage{booktabs}
\usepackage{multirow}
\usepackage{placeins}
\usepackage{hyperref}

\usepackage[preprint]{icml2027}

\usepackage{amsmath}
\usepackage{amssymb}
\usepackage{mathtools}
\usepackage{amsthm}
\usepackage{algorithm}
\usepackage{algorithmic}

\usepackage[capitalize,noabbrev]{cleveref}

\theoremstyle{plain}
\newtheorem{theorem}{Theorem}[section]
\newtheorem{proposition}[theorem]{Proposition}
\newtheorem{lemma}[theorem]{Lemma}

\theoremstyle{definition}

\newtheorem{assumption}[theorem]{Assumption}
\theoremstyle{remark}
\newtheorem{remark}[theorem]{Remark}

\newcommand{\method}{\textsc{CHASE}}
\newcommand{\Prob}{\mathbb{P}}

\newcommand{\tauhat}{\hat{\tau}}

\icmltitlerunning{CHASE: Conformal Heuristic Search for Multi-hop KG Evidence Retrieval}

\begin{document}

\twocolumn[
  \icmltitle{CHASE: Conformal Heuristic Search \\
    for Multi-hop Evidence Retrieval on Knowledge Graphs}

  \begin{icmlauthorlist}
    \icmlauthor{Duong Hien Chi Kien}{vinuni}
    \icmlauthor{Huynh Thanh Trung}{vinuni}
  \end{icmlauthorlist}

  \icmlaffiliation{vinuni}{College of Engineering and Computer Science, VinUniversity, Hanoi, Vietnam}

  \icmlcorrespondingauthor{Duong Hien Chi Kien}{24kien.dhc@vinuni.edu.vn}
  \icmlcorrespondingauthor{Huynh Thanh Trung}{trung.ht@vinuni.edu.vn}

  \icmlkeywords{Conformal Prediction, Knowledge Graphs, Multi-hop Retrieval, Uncertainty Quantification}

  \vskip 0.3in
]

\printAffiliationsAndNotice{}

\begin{abstract}
We study bounded-hop evidence retrieval on knowledge graphs, where a system returns answer entities with evidence walks and aims for the set to contain at least one correct answer with probability at least $1-\alpha$. Graph search prunes branches irreversibly: local per-hop calibration can accumulate errors, while post-hoc conformal filtering after a fixed beam is capped by beam recall. We introduce \method{}, a conformal heuristic search method whose question-level nonconformity score is the smallest pruning threshold at which search reaches a gold answer. For a state-based scorer, this score is computed exactly by a bottleneck dynamic program over graph states, enabling calibrated pruning inside search with one exchangeable score per question. The guarantee is standard marginal split-conformal coverage under exchangeability, but it cannot exceed the $H$-hop reachability ceiling and abstains when the requested level is not certifiable. On WebQSP, CWQ, and BioHopR with $H=2$, exchangeable re-split coverage tracks the target within $0.5$ percentage points above the Hit@1 floor. Same-scorer comparisons isolate set construction: every statistically significant comparison against UaG-style variants and wide CPR-style beams favors \method{}, while narrow beams trade smaller sets for a hard recall cap. Sets can grow near the reachability ceiling, e.g., CWQ at an 80\% target. Conformal training reduces APSS by $20$--$59\%$, and pruned search exactly matches unpruned DP output while visiting $3$--$27\times$ fewer DP states with zero LLM calls.
\end{abstract}

\section{Introduction}
\label{sec:intro}

Multi-hop question answering over a knowledge graph (KG) is useful when a system must return not only an answer entity, but also the graph walk that supports it. This evidence-retrieval view appears in KGQA, KG reasoning, graph-based RAG, and biomedical reasoning systems, where traceable relation paths are needed for downstream verification \citep{Pang2022SurveyInformation,Gu2022KnowledgeBase,Liang2022SurveyKnowledge,Thambi2022TowardsImproving,Luo2023ReasoningGraphs,Li2024SimpleEffective,Han2024RetrievalaugmentedGeneration,Peng2024GraphRetrievalaugmented,Ye2021UnifiedDrugtarget,Bang2023BiomedicalKnowledge,Huang2023FoundationModel,Kim2025BiohoprBenchmark}. In these settings, missing a reachable correct entity is not merely a worse rank: it can remove the evidence chain needed by a reader, verifier, or downstream model.

The standard way to make multi-hop KG retrieval tractable is to search only a small part of the graph. Path-reasoning and KG-RAG methods use reinforcement learning, beam retrieval, heuristic expansion, graph neural retrieval, subgraph retrieval, or LLM-guided graph traversal \citep{Xiong2017DeeppathReinforcement,Das2017GoWalk,Lin2018MultihopKnowledge,Feng2020ScalableMultihop,Zhu2022AnetScalable,Sun2023ThinkongraphDeep,Zhang2023EndtoendBeam,Mavromatis2024GnnragGraph,Huang2024LessMore,He2024GretrieverRetrievalaugmented}. These procedures improve efficiency and often improve accuracy, but pruning is typically optimized for ranking or end-task performance rather than for a user-specified containment guarantee. Once a branch is pruned, no later threshold can recover a gold answer that existed only through that branch.

Conformal prediction offers a complementary goal: return a set guaranteed to contain a correct output with probability at least $1-\alpha$ under exchangeability, using a held-out calibration set and scalar nonconformity scores \citep{Lei2016DistributionfreePredictive,Romano2019ConformalizedQuantile,Angelopoulos2021GentleIntroduction,Hulsman2022DistributionfreeFinitesample}. The guarantee is marginal over future examples, not conditional for every individual question or subgroup \citep{Gibbs2023ConformalPrediction,Bastani2022PracticalAdversarial,Barber2019ConformalPrediction,Campos2024ConformalPrediction}. Recent conformal methods for retrieval and generation calibrate answer sets, passages, claims, or generated outputs \citep{Li2023TraqTrustworthy,Kang2024CragCertified,Deutschmann2023ConformalAutoregressive,Quach2023ConformalLanguage,Chakraborty2025PrincipledContext}. A KG retrieval procedure, however, is a search process with irreversible pruning, hop-dependent scores, and candidate generation that can cap recall before conformal filtering is applied.

Two conformal KGQA directions illustrate the tension. UaG calibrates uncertainty inside a multi-step KG reasoning pipeline with component-wise conformal thresholds \citep{Ni2024TowardsTrustworthy}. This can intervene during reasoning, but per-hop and stop thresholds do not form a single exchangeable question-level score, so errors can accumulate unless conservative budget splits are used. CPR calibrates a query-level path score, restoring the one-score-per-question structure \citep{Lin2026ConformalPath}. In the evaluated retrieve-then-filter protocol, however, CPR filters a fixed candidate beam, so coverage is capped by whether the beam already contains a correct answer. This ceiling is shared by any post-hoc filter over a threshold-independent candidate generator.

We study bounded-hop evidence retrieval: given topic entities $S_q$, hop limit $H$, and KG $G$, return a set of answer-eligible entities with one evidence walk each, such that the set contains at least one gold answer with marginal probability at least $1-\alpha$ over calibration and test questions. The event counts all questions, including those whose answers are absent from the graph or unreachable within $H$ hops. Our experiments use WebQSP \citep{Yih2016ValueSemantic} and CWQ \citep{Talmor2018WebKnowledgeBase} over RoG two-hop Freebase subgraphs \citep{Luo2023ReasoningGraphs} and BioHopR \citep{Kim2025BiohoprBenchmark} over type-feasible PrimeKG subgraphs \citep{Chandak2023PrimeKG}, all with $H=2$.

These qualifications are central to the claims. No bounded-hop conformal wrapper can repair missing KG facts, entity-linking failures, or a hop limit that excludes all gold answers. When calibration contains too few reachable questions for a requested target, \method{} abstains rather than returning an uncertified set; this abstention is counted as noncoverage in unconditional reporting. Conversely, as the requested target approaches the reachability ceiling, calibrated sets may become large because most reachable hard questions must be covered.

\method{} (\textsc{Conformal Heuristic Search}) defines the nonconformity score of a question as the smallest threshold at which the pruned search succeeds. With this definition, the event ``search at threshold $\tau$ finds a gold answer'' is exactly the event ``the question-level score is at most $\tau$''. Thus a split-conformal quantile can be used inside search rather than only after a fixed beam is generated. Exact computation is possible because \method{} uses a deliberately restricted state-based scorer: in the implemented factorized scorer, step and stop scores depend on the question, hop, relation, and destination node, but not on the full path prefix. This yields a bottleneck dynamic program (DP) computing all candidate thresholds in $O(H(|V|+|E|))$ without a beam or path-enumeration cap. The word ``exact'' in this paper refers to this search-score computation and to equality between pruned and unpruned DP outputs; the statistical guarantee remains the usual marginal split-conformal guarantee under exchangeability.

Our contributions are:
\begin{enumerate}
    \item \textbf{In-search conformal pruning.} We calibrate one exchangeable question-level score: the smallest threshold at which search reaches a gold answer. This gives marginal containment coverage with finite-sample split-conformal validity, abstaining when too few calibration questions have reachable answers.
    \item \textbf{Exact beam-free threshold computation.} For the state-based scorer, a bottleneck DP computes exact candidate scores and evidence walks. The pruned test-time DP returns exactly the same set as the unpruned DP in all runs while visiting $3$--$27\times$ fewer states.
    \item \textbf{Conformal training for smaller search sets.} We differentiate through a soft bottleneck DP and differentiable batch quantile to reduce conformal set size while leaving validity to the post-training split-conformal wrapper \citep{Stutz2021LearningOptimal,Angelopoulos2022ConformalRisk,Bates2021DistributionfreeRiskcontrolling}.
    \item \textbf{Controlled experiments.} On $1{,}000$ exchangeable re-splits, coverage tracks the target within $0.5$ points above the Hit@1 floor on WebQSP and CWQ, and reaches $95.0\%$ mean ECR at $\alpha=0.05$ on BioHopR. Same-scorer comparisons show that significant differences against UaG-style variants and wide CPR-style beams favor \method{}; narrow beams remain a trade-off because their small sets come with a hard recall cap.
\end{enumerate}

\section{Related Work}
\label{sec:related_work}

\paragraph{Conformal prediction and KG uncertainty.}
Split conformal prediction constructs prediction sets with distribution-free finite-sample marginal validity under exchangeability \citep{Vovk2005AlgorithmicLearning,Lei2016DistributionfreePredictive,Romano2019ConformalizedQuantile,Angelopoulos2021GentleIntroduction,Hulsman2022DistributionfreeFinitesample}. Extensions study covariate shift, conditional or group-conditional refinements, and NLP applications \citep{Barber2019ConformalPrediction,Gibbs2023ConformalPrediction,Bastani2022PracticalAdversarial,Campos2024ConformalPrediction,Zhou2024ConformalPrediction}. Graph and KG conformal work calibrates answer sets or intervals for link prediction and graph prediction \citep{Zhu2024ConformalizedAnswer,Zhu2025PredicateconditionalConformalized,Zhu2025CertaintyUncertainty,Zhang2025ResidualReweighted}. \method{} instead calibrates a search event: whether bounded-hop graph traversal reaches at least one gold answer and returns an evidence walk.

\paragraph{Conformal retrieval, generation, and multi-stage decisions.}
Conformal methods have been developed for RAG, generated outputs, sampled sequences, retrieved contexts, and claim filtering \citep{Li2023TraqTrustworthy,Kang2024CragCertified,Deutschmann2023ConformalAutoregressive,Quach2023ConformalLanguage,Su2024ApiEnough,Intrator2024StreamliningConformal,Chakraborty2025PrincipledContext}. Sequential and two-stage risk-control work highlights that candidate generation and filtering must be analyzed together \citep{Angelopoulos2022ConformalRisk,Xu2024TwostageRisk,Ge2024StochasticOnline,Vishwakarma2024PruneN}. \method{} addresses a graph-specific form of this issue: if a branch is pruned before it reaches a gold node, no post-hoc conformal filter can recover it.

\paragraph{Path and subgraph retrieval for KG reasoning.}
Path-based KG reasoning includes reinforcement-learning walkers, reward shaping, beam retrieval, heuristic path search, Bellman-Ford-style reasoning, and A*-style scalable reasoning \citep{Xiong2017DeeppathReinforcement,Das2017GoWalk,Lin2018MultihopKnowledge,Fu2019CollaborativePolicy,Zhu2021NeuralBellmanford,Zhu2022AnetScalable,Zhang2023EndtoendBeam}. Modern KG-RAG systems retrieve triples, paths, or subgraphs before LLM or GNN reasoning \citep{Luo2023ReasoningGraphs,Li2024SimpleEffective,Mavromatis2024GnnragGraph,Huang2024LessMore,He2024GretrieverRetrievalaugmented,Han2024RetrievalaugmentedGeneration,Peng2024GraphRetrievalaugmented}. These methods are complementary retrievers or reasoners. \method{} is a calibrated search wrapper for scorers whose state is finite enough for exact bottleneck DP; richer prefix-dependent path encoders can be handled exactly only by expanding the state space or by enumerating paths, which may require caps.

\paragraph{Conformal training.}
Conformal training optimizes models for small calibrated sets while preserving a post-hoc conformal validity mechanism \citep{Stutz2021LearningOptimal,Shi2025DirectPrediction,Yeh2025ConformalRisk,Jia2025CostsensitiveConformal,Noorani2024ConformalRisk}. Risk-control frameworks generalize coverage to other monotone losses \citep{Angelopoulos2021LearnThen,Angelopoulos2022ConformalRisk,Bates2021DistributionfreeRiskcontrolling}. \method{} applies the same principle to graph search by differentiating through a soft bottleneck DP and batch quantile; the guarantee remains post-training and distribution-free for any fixed scorer.

\section{Problem Formulation}
\label{sec:problem}

Let $G=(V,R,E)$ be a knowledge graph. A question $q$ has topic entities $S_q\subseteq V$, gold answer set $A_q\subseteq V$, and an answer-eligibility mask $\mathcal Y_q\subseteq V$. The mask excludes non-answer nodes such as Freebase CVT nodes and biomedical intermediate entities of the wrong type. These nodes may be traversed but are never returned as answers. Each undirected traversal direction is represented as a directed relation label, including an inverse flag when applicable. A walk of length $h\le H$ is
\begin{equation}
p=(v_0,r_1,v_1,\ldots,r_h,v_h), \qquad v_0\in S_q .
\end{equation}
Walks may revisit nodes. A retrieval procedure returns either a set $\widehat C(q)\subseteq \mathcal Y_q$ with one evidence walk per returned entity, or an abstention symbol.

The target is marginal containment:
\begin{equation}
\label{eq:coverage-goal}
\Prob\!\left(\widehat C(q)\cap A_q\neq\emptyset\right)\ge 1-\alpha ,
\end{equation}
where the probability is over the calibration set and the test question. The event includes all questions, including those whose answers are absent from the searchable graph or unreachable within $H$ hops. This is marginal coverage, not conditional coverage for every question type, relation pattern, entity type, or hop distance.

The hop-limited reachability ceiling is
\begin{equation}
\label{eq:rho}
\rho_H=\Prob\!\left(\exists p:\ |p|\le H,\ v_0\in S_q,\ v_{|p|}\in A_q\cap\mathcal Y_q\right).
\end{equation}
No method restricted to $H$-hop evidence walks can exceed $\rho_H$. In all experiments $H=2$. The test-set values are $\rho_2=95.33\%$ on WebQSP, $\rho_2=80.12\%$ on CWQ, and $\rho_2=95.5\%$ on BioHopR.

We report empirical coverage rate (ECR), average prediction set size (APSS), median set size, Hit@1, empty-set share, DP states visited, edges scored, milliseconds per question, and LLM calls. APSS counts returned answer-eligible entities; ECR only requires at least one gold answer.

\section{Method}
\label{sec:method}

\begin{figure*}[t]
\centering
\includegraphics[width=\textwidth]{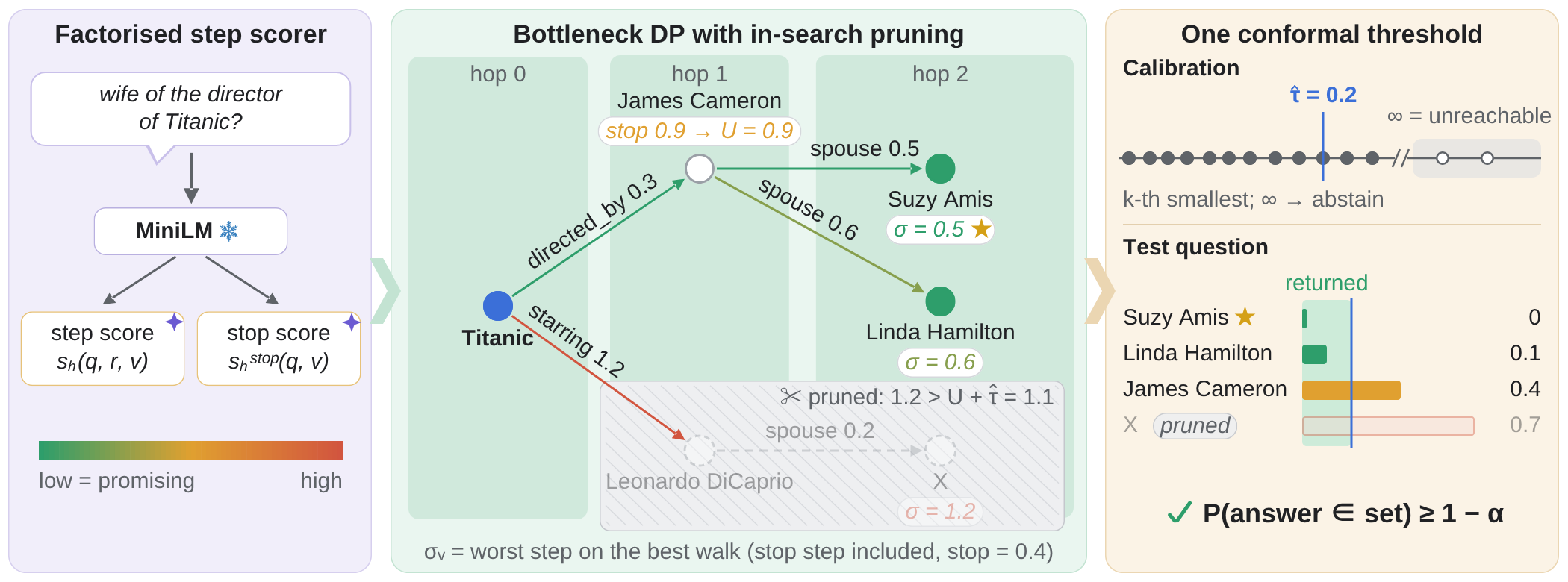}
\caption{Overview of \method{}. A factorized state-based scorer assigns step and stop scores; the bottleneck DP computes the smallest threshold $\sigma_v$ at which each answer-eligible candidate $v$ is returned; and the calibrated gap threshold returns candidates close to the best candidate while pruning weak prefixes. Non-answer nodes may be traversed but are not included in $\sigma_{\min}$, gap calibration, or returned sets.}
\label{fig:method_overview}
\end{figure*}

\subsection{State-based scorer}
All text features are encoded once with a frozen sentence encoder (all-MiniLM-L6-v2; \citealp{Reimers2019SentenceBERT,Wang2020MiniLM}) of dimension $384$. The question embedding is $\mathbf q=\mathrm{Enc}(q)$. Node features concatenate node-name text, type one-hot features, and log-degree:
\begin{equation}
\psi_v=[\mathrm{Enc}(\mathrm{name}_v);\mathrm{onehot}(\mathrm{type}_v);\log(1+\deg v)] .
\end{equation}
Relation features concatenate relation-name text with an inverse-direction flag, $\phi_r=[\mathrm{Enc}(\mathrm{name}_r);\mathrm{inv}(r)]$. Freebase CVT nodes use a zero text vector and are not answer-eligible.

The scorer has step and stop heads. With hop embedding $e_h$, hidden size $256$, and projection size $128$,
\begin{align}
\ell^{\mathrm{step}}_h(q,r,v)
&=w^\top \mathrm{ReLU}\!\left(W_q[\mathbf q;e_h]+W_r\phi_r\right)\notag\\
&\quad+\left\langle P[\mathbf q;e_h],Q\psi_v\right\rangle, \\
\ell^{\mathrm{stop}}_h(q,v)
&={w'}^\top \mathrm{ReLU}\!\left(W'_q[\mathbf q;e_h]\right)\notag\\
&\quad+\left\langle P'[\mathbf q;e_h],Q'\psi_v\right\rangle .
\end{align}
The nonconformity of a step or stop is
\begin{equation}
s=\mathrm{softplus}(-\ell)=-\log \sigma(\ell),
\end{equation}
so smaller values are more promising. The implemented step score depends on $(q,h,r,v)$ but not on the source $u$ or the full prefix. Thus, for a fixed question, relation-side and node-side tables can be precomputed and each edge is scored by lookup and addition.

This restriction is deliberate: it defines the scorer class for which the exact-search claim is made, not a claim that richer path encoders are unnecessary. The DP itself only requires a Markov transition score on a finite state. Adding source-node features to form $s_h(q,u,r,v)$ would preserve the recurrence and $O(H|E|)$ edge scanning, but would forgo part of the factorized lookup used in the implementation. Exactness can also extend to limited finite history by expanding the state: a previous-relation scorer can use states $(v,h,r_{\mathrm{prev}})$, and a previous-type scorer can use $(v,h,\mathrm{type}_{\mathrm{prev}})$. Full prefix-dependent recurrent, GNN-subgraph, or LLM-guided path scorers would require a state for each distinguishable prefix or hidden state, which is exponential in $H$ unless an additional cap or approximation is introduced.

\subsection{Search score over answer-eligible candidates}
For a walk $p=(v_0,r_1,v_1,\ldots,r_h,v_h)$, define
\begin{gather}
\bar s(p)=\max_{1\le i\le h}s_i(q,r_i,v_i),\\
S(p)=\max\{\bar s(p),\lambda s^{\mathrm{stop}}_h(q,v_h)\},
\end{gather}
with $\lambda=1$ in all experiments. A thresholded search at level $\tau$ keeps walks whose every step and final stop score are at most $\tau$; let $R_\tau(q)\subseteq\mathcal Y_q$ denote the set of answer-eligible candidates it returns. For an answer-eligible candidate $v\in\mathcal Y_q$, define
\begin{equation}
\label{eq:sigma-v}
\sigma_v(q)=\min_{p:\,p\to v,\ |p|\le H} S(p),
\end{equation}
with $\sigma_v(q)=+\infty$ if no such walk exists. For $v\notin\mathcal Y_q$, $\sigma_v$ is not used for prediction-set construction. The gold-question score is
\begin{equation}
\label{eq:sigma-star}
\sigma^*(q)=\min_{a\in A_q\cap\mathcal Y_q}\sigma_a(q),
\end{equation}
with $\sigma^*(q)=+\infty$ if no eligible gold answer is reachable.

\begin{lemma}[Exact threshold characterization]
\label{lem:characterization}
For every finite $\tau$ and every $v\in\mathcal Y_q$, $v\in R_\tau(q)$ if and only if $\sigma_v(q)\le \tau$. Consequently,
\begin{equation}
R_\tau(q)\cap A_q\neq\emptyset
\quad\Longleftrightarrow\quad
\sigma^*(q)\le \tau ,
\end{equation}
and returned sets are nested in $\tau$.
\end{lemma}

\subsection{Bottleneck dynamic program}
\label{sec:dp}
Initialize
\begin{equation}
b_0(v)=
\begin{cases}
-\infty, & v\in S_q,\\
+\infty, & v\notin S_q .
\end{cases}
\end{equation}
For $h=1,\ldots,H$, compute
\begin{align}
\label{eq:dp-b}
b_h(v)&=\min_{u\xrightarrow{r}v}\max\{b_{h-1}(u),s_h(q,r,v)\},\\
\label{eq:dp-c}
c_h(v)&=
\begin{cases}
\max\{b_h(v),\lambda s^{\mathrm{stop}}_h(q,v)\}, & v\in\mathcal Y_q,\\
+\infty, & v\notin\mathcal Y_q,
\end{cases}\\
\label{eq:dp-sigma}
\sigma_v&=\min_{1\le h\le H} c_h(v)\qquad (v\in\mathcal Y_q).
\end{align}
Here $b_h(v)$ is the smallest threshold at which search can stand at graph state $(v,h)$, including non-answer intermediate nodes, and $c_h(v)$ is the smallest threshold at which an answer-eligible $v$ is returned at hop $h$. The recurrence is a bottleneck analogue of Bellman-Ford-style dynamic programming \citep{Zhu2021NeuralBellmanford}: max composes a prefix with a new edge, and min selects the best predecessor. One run with threshold $+\infty$ computes all answer-candidate $\sigma_v$ exactly in $O(H(|V|+|E|))$. Thus feasibility for larger $H$ is governed by the number of states and edges in the materialized $H$-hop neighborhood, not by the conformal wrapper itself.

\subsection{Gap score, tie-breaking, and calibration}
Absolute values of $\sigma_v$ are not comparable across questions. \method{} therefore measures every answer-eligible candidate relative to the question's most confident answer-eligible candidate:
\begin{equation}
\sigma_{\min}(q)=\min_{v\in\mathcal Y_q}\sigma_v(q),\qquad
g_v(q)=\sigma_v(q)-\sigma_{\min}(q).
\end{equation}
If no answer-eligible candidate is reachable, $\sigma_{\min}=+\infty$ and the test output is empty. Otherwise, the gold gap is
\begin{equation}
g^*(q)=\min_{a\in A_q\cap\mathcal Y_q}g_a(q),
\end{equation}
with $g^*(q)=+\infty$ when no eligible gold is reachable. Since $\sigma_{\min}$ uses no labels, $g^*$ remains one exchangeable score per question. A finite threshold $\tau_g$ returns $\{v\in\mathcal Y_q:g_v\le\tau_g\}$ and contains a gold answer iff $g^*\le\tau_g$.

To break bottleneck ties, let $t_v(q)=\lambda s^{\mathrm{stop}}_{h_v}(q,v)$ be the stop score at the first hop attaining $\sigma_v$. Let $v_0$ be the lexicographically smallest candidate in $\mathcal Y_q$ under $(\sigma_v,t_v,\mathrm{id}(v))$. Node scores are ordered pairs
\begin{gather}
z_v(q)=\left(g_v(q),\,t_v(q)-t_{v_0}(q)\right),\\
z^*(q)=\min_{a\in A_q\cap\mathcal Y_q}z_a(q),
\end{gather}
ordered lexicographically. The top answer-eligible candidate has $z_{v_0}=(0,0)$.

Given calibration scores $V_i=z^*(q_i)$ for $i=1,\ldots,n$, define
\begin{equation}
k=\lceil (n+1)(1-\alpha)\rceil .
\end{equation}
If $k\le n$ and the $k$th ordered score $V_{(k)}$ has finite gap, set $\tauhat=V_{(k)}=(\tauhat_g,\tauhat_t)$. Otherwise set $\tauhat=+\infty$ and abstain for that target level. Abstention means no candidate set is returned; it is counted as noncoverage in the unconditional guarantee of \cref{thm:coverage}, not as a selective-prediction guarantee on the non-abstained subset. A downstream system should therefore treat abstention as ``no certified evidence set'' and invoke any fallback outside the stated conformal guarantee.

\subsection{Test-time pruning}
At test time, the DP can be pruned without changing the returned set. Let $U$ be the best answer-eligible candidate score found at previous hops. At hop $h$, only expand states with $b_{h-1}(u)\le U+\tauhat_g$ and only retain edges with $\max\{b_{h-1}(u),s_h(q,r,v)\}\le U+\tauhat_g$. Since $U\ge\sigma_{\min}$, every candidate whose final gap is at most $\tauhat_g$ keeps an exact best walk. After the DP, filter by $z_v\preceq\tauhat$.

\begin{algorithm}[t]
\caption{\method{} test-time search}
\label{alg:chase}
\begin{algorithmic}[1]
\STATE \textbf{Input:} question $q$, topics $S_q$, threshold $\tauhat=(\tauhat_g,\tauhat_t)$, hop limit $H$, scorer tables, answer-eligibility mask $\mathcal Y_q$
\IF{$\tauhat=+\infty$}
    \STATE \textbf{return} abstain
\ENDIF
\STATE $b_0[v]\leftarrow -\infty$ for $v\in S_q$, and $+\infty$ otherwise; $U\leftarrow+\infty$
\FOR{$h=1$ to $H$}
    \STATE $t\leftarrow U+\tauhat_g$; $F\leftarrow\{u:b_{h-1}[u]\le t\}$
    \STATE Gather out-edges $(u,r,v)$ of $F$
    \STATE $\mathrm{val}(u,r,v)\leftarrow \max\{b_{h-1}[u],s_h(q,r,v)\}$
    \STATE Drop edges with $\mathrm{val}>t$
    \STATE $b_h[v]\leftarrow \min_{(u,r):u\xrightarrow{r}v}\mathrm{val}(u,r,v)$; store back-pointers
    \STATE $c_h[v]\leftarrow \max\{b_h[v],\lambda s^{\mathrm{stop}}_h(q,v)\}$ for reachable $v\in\mathcal Y_q$
    \STATE $U\leftarrow \min\{U,\min_{v\in\mathcal Y_q} c_h[v]\}$
\ENDFOR
\IF{no reachable $v\in\mathcal Y_q$}
    \STATE \textbf{return} empty set
\ENDIF
\STATE $\sigma_v\leftarrow \min_h c_h[v]$ for $v\in\mathcal Y_q$; compute $z_v=(\sigma_v-\sigma_{\min},t_v-t_{v_0})$
\STATE \textbf{return} $\{v\in\mathcal Y_q:z_v\preceq\tauhat\}$ sorted by $z_v$, with walks from back-pointers
\end{algorithmic}
\end{algorithm}

\subsection{Training}
Training has two stages. Stage 1 uses weighted binary cross-entropy on step and stop labels. Positive steps are edges appearing on retained gold walks of length at most $H$; positive stops are gold answers at the end of those walks. To reduce coincidental positives, only relation patterns whose relation--question similarity is within $\delta=0.1$ of the best pattern are kept, with at most $64$ paths per question. Negatives are resampled each epoch: hard negatives are other edges leaving gold states, easy negatives are random edges, and stop negatives include intermediate gold nodes, hard-negative targets, and random hop--node pairs:
\begin{equation}
L_1=\mathrm{BCE}_w(\mathrm{steps})+\beta\,\mathrm{BCE}_w(\mathrm{stops}),\qquad \beta=1.
\end{equation}

Stage 2 directly targets conformal set size. A batch of $128$ questions is split into $B_1,B_2$. The DP replaces max and min by smooth max/min at temperature $T=0.1$, producing differentiable $\widetilde\sigma_v$. On reachable questions in $B_1$, compute a soft gold gap $\widetilde g^*$ and a differentiable batch quantile $\tau_B$ at level $1-\alpha_{\mathrm{eff}}$, where $\alpha_{\mathrm{eff}}=1-(1-\alpha)/\rho_{\mathrm{train}}$. On $B_2$, compute
\begin{equation}
C(q)=\sum_{v\in\mathcal Y_q\setminus A_q}\sigma\!\left(\frac{\tau_B-g_v(q)}{T_c}\right),\qquad T_c=0.1,
\end{equation}
and optimize
\begin{equation}
L_2=\frac{1}{|B_2|}\sum_{q\in B_2}\log(1+C(q))+\mu L_1,\qquad \mu=0.5.
\end{equation}
All path caps, temperatures, and loss weights are fixed before final calibration. The validity guarantee is post-training and holds for any fixed scorer; Stage 2 only changes efficiency.

\section{Coverage Guarantee}
\label{sec:theory}

\begin{assumption}
\label{assump:main}
We assume: (A1) calibration and test questions are exchangeable; (A2) the scorer, $\lambda$, $H$, answer-eligibility rule, and all hyperparameters are fixed before final calibration scores and test labels are used; and (A3), used only for the upper bound, the finite values among $V_1,\ldots,V_{n+1}$ are distinct with probability one, while ties at $+\infty$ are allowed.
\end{assumption}

Let $F$ denote the event that $\tauhat<+\infty$ and the returned set contains a gold answer, and let $N=\{\tauhat=+\infty\}$.

\begin{theorem}[Marginal coverage and ceilings]
\label{thm:coverage}
Under (A1)--(A2),
\begin{align}
\Prob(F)&\ge 1-\alpha-\Prob(N),\\
\Prob(F)&\le \rho_H .
\end{align}
Under (A3) as well,
\begin{equation}
\Prob(F)\le 1-\alpha+\frac{1}{n+1}.
\end{equation}
If questions are i.i.d. and $k\le n$, then
\begin{equation}
\Prob(N)=\Prob\!\left(\mathrm{Bin}(n,\rho_H)<k\right).
\end{equation}
\end{theorem}

\paragraph{Proof sketch.}
The split-conformal quantile lemma applies to any total order, hence to the lexicographic scores $V_i=z^*(q_i)$. By exchangeability, $V_{n+1}\preceq V_{(k)}$ with probability at least $k/(n+1)\ge1-\alpha$. On $\{\tauhat<+\infty\}$, \cref{lem:characterization} turns $V_{n+1}\preceq\tauhat$ into the event that the returned set contains a gold answer; the remaining mass is the abstention event $N$. This yields the lower bound. Unreachable questions have $z^*=(+\infty,\cdot)$ and cannot be covered, giving the ceiling $\rho_H$. Under (A3), on $F$ the finite test score has rank at most $k$ among $n+1$ scores, so $\Prob(F)\le k/(n+1)<1-\alpha+1/(n+1)$. Finally, $\tauhat=+\infty$ iff fewer than $k$ calibration scores are finite, which is binomial under i.i.d. sampling.

\begin{proposition}[Retrieve-then-filter ceiling]
\label{prop:retrieve-filter}
Consider any method that constructs a threshold-independent candidate set $C(q)$ and then applies any conformal filter to $C(q)$. Its found probability is at most
\begin{equation}
r_C=\Prob(C(q)\cap A_q\neq\emptyset).
\end{equation}
For \method{} with exhaustive $H$-hop DP over the searchable graph and answer-eligibility mask, the corresponding ceiling is $\rho_H$.
\end{proposition}

\begin{remark}[Hit@1 floor]
When a finite threshold is used and at least one answer-eligible candidate is reachable, the top candidate $v_0$ has $z_{v_0}=(0,0)$ and is always returned. Thus coverage cannot fall below Hit@1. This explains flat regions in the experiments at low requested coverage.
\end{remark}

\section{Experiments}
\label{sec:experiments}

\subsection{Setup}
We evaluate on three datasets. WebQSP uses Freebase two-hop RoG subgraphs with $283$ calibration and $1{,}628$ test questions; $\rho_2=95.33\%$. CWQ uses Freebase two-hop RoG subgraphs with $3{,}519$ calibration and $3{,}531$ test questions; $\rho_2=80.12\%$. BioHopR uses full PrimeKG with type-feasible subgraphs, $1{,}520$ calibration and $1{,}518$ test questions; $\rho_2=95.5\%$ and questions have about $33$ gold answers on average \citep{Kim2025BiohoprBenchmark}. BioHopR questions specify the target answer type through benchmark question/type metadata available at test time. The type-feasible filter therefore defines the candidate answer universe from the benchmark metadata; it does not infer answer type from the gold labels of the test instance. All experiments use $H=2$, three training seeds, fixed official calibration/test splits, CPU-only Apple-silicon hardware, and zero LLM calls. The released RoG neighborhoods stop at two hops, and BioHopR contains one- and two-hop questions; deeper-hop experiments are therefore not part of the reported benchmark protocol.

The learned scorer and all hyperparameters are fixed before computing final conformal thresholds. Final calibration labels are used only to compute $\tauhat$. CWQ also uses a separate $2{,}768$-question validation split from RoG train for early stopping; the official validation split is used as calibration. Further split details appear in Appendix~\ref{app:data-separation}.

We use two protocols. Official splits provide main tables. For validity and equal-coverage comparisons, calibration and test questions are pooled and randomly re-partitioned $1{,}000$ times with the original sizes, keeping the scorer fixed; these re-splits are exchangeable by construction and are the main empirical validity check. WebQSP and CWQ use $\alpha\in\{0.05,0.1,0.2,\ldots,0.8\}$. BioHopR uses $\alpha=0.04$ to $0.12$ in steps of $0.005$ because its Hit@1 floor is about $89\%$.

We report two kinds of baselines. Reported CPR and UaG numbers use the systems and splits reported by the CPR paper, so they mix scorer, retrieval, preprocessing, and procedure differences; they are included for context and interpreted cautiously. The more controlled comparisons use the trained \method{} scorer, the same subgraphs, train/calibration/test splits, hop limit, answer-eligibility masks, and calibration protocol. These same-scorer variants isolate set construction: UaG-style per-hop thresholds, UaG-style Bonferroni thresholds, CPR-style beams with $B\in\{8,32,128\}$ under two calibration rules, and conformal top-$K$. In the same-scorer baselines, every method sees the same answer-eligible candidate universe; only pruning, candidate generation, and calibration differ. They are controlled variants rather than claims against every possible tuned beam, scoring function, or calibration rule. Appendix \ref{app:baselines} gives implementation details.

\begin{table*}[t]
\caption{Official-split main results, mean $\pm$ std over three seeds. ``States'' gives pruned/full DP states. CWQ abstains at $\alpha\le0.1$ because too few calibration questions have reachable answers.}
\label{tab:main_results}
\centering
\small
\begin{tabular}{llrrrrr}
\toprule
Dataset & $\alpha$ & Target & ECR & APSS & Median & States \\
\midrule
WebQSP & 0.1 & 90 & $88.8\pm1.3$ & $22.41\pm5.76$ & 10.3 & 45/462 \\
WebQSP & 0.2 & 80 & $78.2\pm1.9$ & $9.08\pm1.19$ & 3.3 & 27/462 \\
WebQSP & 0.4 & 60 & $57.5\pm1.8$ & $1.75\pm0.40$ & 1.0 & 18/462 \\
WebQSP & 0.5--0.8 & 50--20 & $55.4\pm2.3$ & $1.00\pm0.00$ & 1.0 & 17/462 \\
\midrule
CWQ & 0.05,0.1 & 95,90 & abstain & -- & -- & -- \\
CWQ & 0.2 & 80 & $79.4\pm0.1$ & $129.07\pm1.83$ & 99.0 & 114/328 \\
CWQ & 0.3 & 70 & $69.2\pm1.0$ & $14.57\pm1.00$ & 8.3 & 35/328 \\
CWQ & 0.5 & 50 & $49.8\pm1.1$ & $3.52\pm0.41$ & 2.0 & 18/328 \\
CWQ & 0.7,0.8 & 30,20 & $32.9\pm0.9$ & $1.00\pm0.00$ & 1.0 & 15/328 \\
\midrule
BioHopR & 0.05 & 95 & $93.3\pm0.1$ & $45.75\pm9.90$ & 15.7 & 94/116 \\
BioHopR & 0.08 & 92 & $90.7\pm0.2$ & $18.22\pm5.55$ & 5.3 & 85/116 \\
BioHopR & 0.10 & 90 & $89.0\pm0.4$ & $1.31\pm0.57$ & 1.0 & 77/116 \\
BioHopR & $\ge0.105$ & $\le89.5$ & $89.0\pm0.4$ & $0.98\pm0.00$ & 1.0 & 77/116 \\
\bottomrule
\end{tabular}
\end{table*}

\subsection{Coverage validity}
\begin{figure*}[t]
\centering
\includegraphics[width=\textwidth]{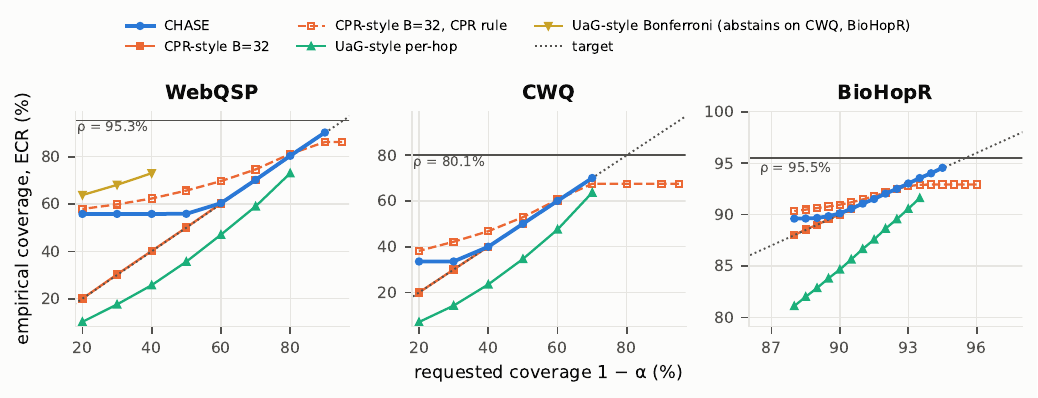}
\caption{Requested coverage $1-\alpha$ versus empirical coverage, averaged over $1{,}000$ calibration/test re-splits and three seeds with the same trained scorer. \method{} follows the target up to the reachability ceiling, with a flat start at the Hit@1 floor. UaG-style per-hop calibration under-covers; the CPR rule over-covers at low targets and plateaus below high targets because of beam recall.}
\label{fig:coverage_vs_target}
\end{figure*}

\Cref{tab:main_results,fig:coverage_vs_target} summarize validity. Above the floor, re-split mean ECR equals the target within $0.5$ points on WebQSP and CWQ: WebQSP means are $90.2$, $80.4$, $70.2$, and $60.4$ at targets $90$, $80$, $70$, and $60$; CWQ means are $79.6$, $70.0$, $60.0$, $50.0$, and $40.0$ at targets $80$ through $40$. BioHopR re-split mean ECR is $95.0\%$ at $\alpha=0.05$. Official-split deviations are consistent with calibration noise and split mismatch rather than with the exchangeable re-split validity check: WebQSP has only $283$ calibration questions, and all listed official values are within the re-split 5--95\% band except one near-boundary seed on WebQSP at $\alpha=0.4$ ($55.5$ vs.\ $55.9$) and one on CWQ at $\alpha=0.3$ ($68.1$ vs.\ $68.2$); BioHopR official coverage is $1$--$2$ points low because test reachability is lower than calibration reachability ($95.5\%$ versus $96.5\%$). On CWQ, the official split abstains at $\alpha\le0.1$; at $\alpha=0.2$, the calibration reachability margin is only $19$ questions, and $23.7\%$ of re-splits abstain. Appendix \ref{app:data-separation} gives an additional CWQ split diagnostic: an earlier train-drawn calibration set had more seen questions than the official validation and test sets, producing undercoverage before switching to official validation calibration.

\subsection{Reported and controlled comparisons}
Reported equal-coverage details are shown in \cref{fig:webqsp_reported_equal_coverage,tab:reported_equal} in the appendix. At matched coverage, \method{} returns sets $2.1$--$2.7\times$ smaller than reported CPR on WebQSP at the non-floor points and has APSS ratios $0.06$ and $0.08$ against reported UaG. On CWQ, \method{} is smaller than reported CPR at $42.8$--$68.1\%$ coverage, with ratios $0.35$--$0.82$, and much smaller than reported UaG. The exception is CWQ at $76.6\%$ coverage: \method{} has ratio $1.71$, close to the $\rho_2\approx80\%$ reachability ceiling where its sets grow quickly. The same phenomenon appears in \cref{tab:main_results}: at the 80\% target on CWQ, APSS is $129.07$ and median size is $99.0$. The full CWQ plot appears in \cref{fig:cwq_reported_equal_coverage}.

The same-scorer details in \cref{fig:webqsp_same_scorer,tab:bootstrap_summary} isolate procedure differences. Every significant row against UaG-style variants and CPR-style $B=128$ favors \method{} across all three datasets. Narrow beams are a trade-off: $B=8$ is significantly smaller on WebQSP at the coverage levels it reaches, but its reachability is capped at $76.9\%$ on WebQSP, $52.9\%$ on CWQ, and $90.9\%$ on BioHopR. Conformal top-$K$ is smaller at mid coverage under the same scorer, especially on BioHopR, while the gap score is more favorable at high coverage; see \cref{fig:webqsp_gap_vs_rank}. Practically, the gap statistic is most useful when the user needs high coverage close to the reachable ceiling or wants an in-search pruning threshold. Rank calibration is a strong same-scorer alternative at some mid-coverage levels when a fixed number of top candidates is acceptable.

Cost is CPU-feasible in the evaluated settings. \method{} reaches a gold answer for $95.3\%$ of WebQSP, $80.1\%$ of CWQ, and $95.5\%$ of BioHopR test questions. Empty sets occur for $0\%$ of WebQSP, $0.06\%$ of CWQ, and $2.4\%$ of BioHopR questions. It uses zero LLM calls and runs in about $7$ ms per Freebase question and about $2$ ms on BioHopR, with $4{,}572$, $4{,}314$, and $5{,}967$ edges scored on WebQSP, CWQ, and BioHopR respectively. Scoring $1$ million edges with the factorized scorer takes about $37$ ms. The largest reported BioHopR type-feasible test subgraph has $632{,}134$ directed edges, and without type filtering the two-hop p90 is about $1.1$ million edges; these figures indicate that neighborhood materialization, not conformal calibration, is the limiting factor for larger $H$. The pruned DP returns exactly the same set as the unpruned DP on every test question and visits $3$--$27\times$ fewer DP states.

\subsection{Ablation: conformal training}
Stage 2 reduces APSS at matched coverage by $20$--$59\%$ (\cref{tab:stage2}). Hit@1 increases from $50.8$ to $55.4\%$ on WebQSP, from $29.8$ to $32.9\%$ on CWQ, and from $82.9$ to $89.0\%$ on BioHopR. Thus, on the ranking metric reported here, conformal training improves rather than degrades the top-candidate floor. Since both stages are calibrated by the same split-conformal rule, coverage remains valid for the fixed trained scorer; the gain is efficiency.

\section{Conclusion and Limitations}
\label{sec:conclusion}

\method{} turns in-search multi-hop KG pruning into a single conformal prediction problem by defining a question's score as the smallest threshold at which search reaches a gold answer. For a state-based scorer, this score is computed exactly with a bottleneck DP, allowing calibrated pruning during search while preserving marginal split-conformal validity under exchangeability. On WebQSP, CWQ, and BioHopR, coverage validity holds over exchangeable re-splits; same-scorer significant comparisons against UaG-style variants and wide beams favor \method{}; conformal training reduces APSS; and search is CPU-feasible with zero LLM calls.

The method has important limitations. The empirical evaluation is two-hop: the RoG subgraphs stop at two hops and BioHopR contains one- and two-hop questions. The DP is defined for larger $H$, but deeper unrestricted neighborhoods may increase both computation and prediction-set size; feasibility depends on the materialized neighborhood and expanded state size. Coverage cannot go below the Hit@1 floor: $55.4\%$ on WebQSP, $32.9\%$ on CWQ, and $89.0\%$ on BioHopR. Sets grow quickly near the reachability ceiling, especially on CWQ at $77$--$80\%$ coverage and on BioHopR at the 96\% target, where APSS is $200.90$. A rank threshold gives smaller sets at mid coverage under the same scorer, and narrow $B=8$ beams are not beaten at the levels they reach, although they impose a hard coverage cap. The guarantee is marginal and relies on exchangeability; dependence within CWQ groups makes theoretical intervals somewhat too narrow, and official-split reachability or topic-composition shifts can move coverage by one or more points. Exact DP requires a state-based or finite-history scorer; full prefix-dependent encoders require state expansion, approximation, or capped enumeration. BioHopR uses benchmark answer-type metadata to define the answer-eligible universe; if answer type had to be predicted, that additional source of error would need to be calibrated or evaluated separately. BioHopR labels follow a single bridge entity, so correct answers reachable through other bridges may be counted as wrong, inflating APSS. Returned walks are graph-valid paths evaluated by endpoint containment; their semantic usefulness or faithfulness is not scored. In biomedical or clinical-adjacent uses, KG incompleteness or erroneous graph evidence may mislead downstream users if returned paths are treated as validated mechanisms. Sensitivity to $\lambda$, $H$, the encoder, both training temperatures, calibration size, and prefix-dependent scorers was not studied.

\section*{Code Availability}
Code, configurations, and scripts to reproduce all experiments are available at \url{https://github.com/chikien07012006/CHASE}.

\section*{Impact Statement}
This paper studies calibrated pruning for multi-hop evidence retrieval on knowledge graphs. Its intended benefit is to make retrieval systems more transparent about their uncertainty: instead of returning a fixed number of candidates, \method{} returns a set whose marginal probability of containing a correct answer is controlled, and it abstains when a requested level cannot be certified. This can help downstream readers, verifiers, or language models decide how much evidence to inspect.

The guarantee also has limits that matter for deployment. It is marginal over questions and relies on exchangeability between calibration and test data; it does not guarantee coverage for individual questions, subgroups, or shifted query distributions, and it cannot exceed the hop-limited reachability of the graph. Knowledge graphs are incomplete and may contain errors or biases, so a returned evidence walk is a graph-valid path, not a validated explanation. One of our benchmarks is biomedical; in clinical or drug-discovery settings, returned paths should be treated as hypotheses for expert review, not as evidence of mechanism or as a basis for treatment decisions. Larger prediction sets near high coverage targets can also shift the burden of verification to users. We do not foresee other specific negative societal consequences beyond those common to retrieval and question-answering systems.

\section*{AI Disclosure Statement}
Large language models were used in preparing this manuscript. A first draft of the text, including the literature search that produced candidate references, was generated by an automated LLM paper-writing pipeline (PaperOrchestra, run with OpenAI GPT-5.5 for writing and review and GPT-5.4-mini for web search) from author-written materials: the method description, theory notes, experimental logs, result tables, and figures. An LLM coding assistant (Claude) was used to adapt that pipeline, edit the \LaTeX{} source, and cross-check reported numbers against the experiment logs. The method, theory, experiments, and all reported results were produced by the authors; no LLM generated or altered experimental data. The authors reviewed and edited the full text, checked every reported number against the experiment logs, verified the cited references, and take full responsibility for the content of this paper.

\clearpage
\bibliography{references}
\bibliographystyle{icml2027}

\newpage
\appendix
\onecolumn

\section{Full Proofs}
\label{app:proofs}

\begin{proof}[Proof of \cref{lem:characterization}]
Fix a finite threshold $\tau$ and candidate $v\in\mathcal Y_q$. If $v\in R_\tau(q)$, then thresholded search returned $v$, so there exists a walk $p$ ending at $v$ with every step score at most $\tau$ and final stop score at most $\tau/\lambda$. Thus $S(p)\le\tau$, and by definition $\sigma_v(q)\le S(p)\le\tau$. Conversely, if $\sigma_v(q)\le\tau$, then there exists a walk $p$ ending at $v$ with $S(p)\le\tau$. Hence every step on $p$ and its final stop decision pass threshold $\tau$, so search returns $v$. Taking a minimum over eligible gold answers gives $R_\tau(q)\cap A_q\neq\emptyset$ iff $\sigma^*(q)\le\tau$. Nestedness follows because increasing $\tau$ cannot invalidate a surviving walk.
\end{proof}

\begin{proposition}[Exact DP]
\label{prop:exact-dp-app}
For the state-based scorer in \cref{sec:method}, one DP run with threshold $+\infty$ computes all $\sigma_v(q)$ for $v\in\mathcal Y_q$ exactly in $O(H(|V|+|E|))$. A thresholded run with level $\tau$ returns exactly $R_\tau(q)$.
\end{proposition}

\begin{proof}
We prove by induction that $b_h(v)$ equals the minimum possible maximum step score over all length-$h$ walks from $S_q$ to $v$. The base case $h=0$ holds by definition: the empty walk exists exactly for topic entities and has bottleneck $-\infty$. For the induction step, any length-$h$ walk to $v$ decomposes into a length-$(h-1)$ walk to some predecessor $u$ followed by edge $u\xrightarrow r v$. Its maximum step score is $\max\{B,s_h(q,r,v)\}$ where $B$ is the prefix bottleneck. Minimizing over all prefixes and predecessors gives \cref{eq:dp-b}. \Cref{eq:dp-c} adds the stop score for answer-eligible candidates and sets non-candidates to $+\infty$ for return purposes. \Cref{eq:dp-sigma} minimizes over allowable stopping hops. Thus $\sigma_v$ is exact. Each hop scans each directed edge at most once, plus linear node work, giving $O(H(|V|+|E|))$. If thresholding removes only states or edges whose current bottleneck exceeds $\tau$, no walk with final score at most $\tau$ can use them; all walks with score at most $\tau$ remain. By \cref{lem:characterization}, the thresholded run returns exactly $R_\tau(q)$.
\end{proof}

\begin{proof}[Proof of \cref{thm:coverage}]
Let $V_1,\ldots,V_n$ be calibration scores and $V_{n+1}$ be the test score. The score space is totally ordered by lexicographic order on pairs, with $+\infty$ ordered after all finite gaps. By exchangeability, the standard split-conformal argument yields
\[
\Prob(V_{n+1}\preceq V_{(k)})\ge \frac{k}{n+1}\ge 1-\alpha .
\]
When $V_{(k)}$ is finite, $V_{n+1}\preceq V_{(k)}$ is equivalent to the test returned set containing a gold answer by the exact characterization for the pair score. When $V_{(k)}$ is infinite, \method{} abstains; this is event $N$. Therefore $\Prob(F)\ge 1-\alpha-\Prob(N)$.

If a test question has no reachable eligible gold answer within $H$ hops, then $z^*=(+\infty,\cdot)$ and no finite returned set can contain a gold answer. Thus $\Prob(F)\le \Prob(z^*<+\infty)=\rho_H$.

For the upper bound, assume (A3). Break ties at infinity arbitrarily; finite ties occur with probability zero. On $F$, the test score is finite and $V_{n+1}\preceq V_{(k)}$. Since no finite calibration score ties $V_{n+1}$, the test finite rank among all $n+1$ scores is at most $k$. Thus $\Prob(F)\le k/(n+1)<1-\alpha+1/(n+1)$.

Finally, $\tauhat=+\infty$ iff fewer than $k$ calibration scores are finite. Under i.i.d. sampling, each calibration score is finite with probability $\rho_H$, giving $\Prob(N)=\Prob(\mathrm{Bin}(n,\rho_H)<k)$.
\end{proof}

\begin{proof}[Proof of \cref{prop:retrieve-filter}]
If the threshold-independent candidate set $C(q)$ contains no gold answer, then no later filter or threshold applied to $C(q)$ can output a gold answer. Hence the found event is a subset of $\{C(q)\cap A_q\neq\emptyset\}$ and has probability at most $r_C$. For exhaustive $H$-hop \method{}, the candidate generator is the set of all answer-eligible nodes reachable within $H$ hops; its recall is exactly $\rho_H$.
\end{proof}

\section{Data Separation and Calibration Protocol}
\label{app:data-separation}

WebQSP uses $283$ calibration questions, corresponding to $10\%$ of train under the CPR protocol, and the official $1{,}628$-question test set. CWQ uses RoG train for model training, a $2{,}768$-question validation split by seed-question group for early stopping, official validation as calibration ($3{,}519$ questions), and official test for evaluation ($3{,}531$ questions). BioHopR uses a $70/15/15$ split by topic entity: $7{,}089$ train, $1{,}520$ calibration, and $1{,}518$ test questions; no topic entity appears in two parts. The final conformal threshold is computed only after the scorer and hyperparameters are fixed.

The post-training conformal guarantee in \cref{thm:coverage} is stated for any fixed scorer and therefore does not depend on the training loss. If calibration labels were used to adapt the scorer or select among many scorers, the fixed-scorer assumption would need an additional validation/calibration split or a selection-aware conformal argument. The reported final-threshold computation uses the calibration split only after model training and checkpoint selection.

For CWQ, the official validation split is used as calibration because it is constructed like the official test split. Earlier train-drawn calibration splits were easier than test due to a larger share of ``seen'' questions with overlapping topic entities and answer sets; the seen-question share was $36\%$ in the train-drawn calibration set, $23\%$ in official validation, and $27\%$ in test. Seen questions were covered more often, so the train-drawn calibration set produced official-split ECR $4$--$5$ points below target at $\alpha=0.4$--$0.7$ for all seeds. The official validation calibration avoids using test labels while better matching the test distribution.

For BioHopR, official coverage is lower than the re-split validity estimate primarily because calibration reachability is $96.5\%$ whereas test reachability is $95.5\%$. This is a distribution-shift diagnostic, not a change to the conformal mechanism: the formal guarantee is for exchangeable calibration and test questions.

\section{Same-Scorer Baseline Definitions}
\label{app:baselines}

All same-scorer baselines use the trained \method{} scorer, the same calibration and test questions, the same $H=2$ searchable subgraphs, and the same answer-eligibility mask $\mathcal Y_q$. Thus differences in \cref{tab:bootstrap_summary} are due to set construction rather than to a different candidate universe.

\paragraph{UaG-style per-hop.}
This variant calibrates one threshold for each component: hop-1 step scores, hop-2 step scores, and stop scores. Each component is calibrated at level $\alpha$. The resulting procedure can prune during reasoning but does not combine the components into a single exchangeable question-level score.

\paragraph{UaG-style Bonferroni.}
This variant uses the same component scores as UaG-style per-hop, but calibrates each component at level $\alpha/(H+1)$. This is conservative and can abstain when unreachable calibration examples make the split levels infeasible.

\paragraph{CPR-style beams.}
The CPR-style beam baselines use TreeG, the tree-structured beam search used by CPR \citep{Lin2026ConformalPath}. Each kept path branches into its $B$ best outgoing edges, and the $B$ best paths are retained per hop for $B\in\{8,32,128\}$. The path value is the worst step score, and the answer value uses the same final stop combination as \method{}; when $B$ is unbounded this value equals the DP score $\sigma_v$. We evaluate both \method{}'s split rule, which abstains when the conformal score is infinite, and the CPR rule, which maps infinite scores to $10^9$, uses linear-interpolation quantiles, and replaces an empty set by the best candidate.

\paragraph{Conformal top-$K$.}
Top-$K$ is an ablation, not a reported external method. It uses the same DP scores and candidate order as \method{}, but calibrates the rank of the best gold answer rather than a gap threshold. This isolates whether \method{}'s relative gap statistic or a rank statistic gives smaller sets under the same scorer.

\section{Implementation Details}
The implementation stores directed adjacency in compressed sparse row form. At hop $h$, it gathers all edges leaving the current frontier, computes vectorized bottleneck values, drops values above the pruning threshold, sorts by destination and value, and keeps the first edge per destination as the minimizing predecessor. Back-pointers store predecessor node, relation, and hop, allowing reconstruction of one evidence walk per returned node. The same scalar key used for sorting implements the lexicographic order on $(g,t)$ pairs.

For calibration, the DP is run unpruned with threshold $+\infty$ to obtain all answer-candidate $\sigma_v$ and the gold minimum. For test, \cref{alg:chase} is used. The implementation was checked by 357 unit tests, including brute-force walk enumeration on random graphs, equality of pruned and unpruned returned sets, split-conformal simulations with infinite scores, tie-breaking checks, and convergence of the soft DP to the hard DP as temperature decreases. Stage 1 uses at most $50$ epochs with learning rate $10^{-3}$ and batch size $64$; Stage 2 uses at most $20$ epochs with learning rate $3\cdot 10^{-4}$ and batch size $128$. Training uses $\alpha=0.1$ on WebQSP and BioHopR and $\alpha=0.3$ on CWQ. Training time per seed is about $10$ minutes on WebQSP and about $1.5$ hours on CWQ on the CPU-only laptop.

The practical cost of the exact DP is linear in the number of scanned directed edges times the number of retained finite-history states. With the implemented factorized scorer, scoring $1$ million edges takes about $37$ ms, and the reported H=2 test runs score $4{,}572$, $4{,}314$, and $5{,}967$ edges per question on WebQSP, CWQ, and BioHopR respectively. A source-dependent Markov scorer would retain exactness but would need edge-wise scoring rather than the same relation/destination lookup; a finite-history scorer multiplies the state graph by the number of history states.

\section{Dataset Details}
\label{app:datasets}
\begin{table}[h]
\caption{Dataset statistics. Reachability $\rho_h$ is the test fraction with at least one gold answer reachable within $h$ hops.}
\label{tab:dataset_stats}
\centering
\begin{tabular}{lrrrrr}
\toprule
Dataset & Calibration & Test & Answer in graph & $\rho_1$ & $\rho_2$ \\
\midrule
WebQSP & 283 & 1,628 & 95.64\% & 66.28\% & 95.33\% \\
CWQ & 3,519 & 3,531 & 80.66\% & 43.95\% & 80.12\% \\
BioHopR & 1,520 & 1,518 & 95.5\% & 27.6\% & 95.5\% \\
\bottomrule
\end{tabular}
\end{table}

WebQSP and CWQ use RoG two-hop Freebase subgraphs, so reachability stops growing after $H=2$ within the released searchable neighborhoods. BioHopR uses full PrimeKG with $134{,}437$ nodes, $10$ node types, $31$ relations, and $8.2$M directed edges. Entity names are matched to PrimeKG nodes of the stated type; unmatched questions are kept and count as misses. BioHopR type-feasible test subgraphs have median $414$ directed edges, p90 $32{,}764$, and maximum $632{,}134$; without the type filter, two-hop neighborhoods have p90 about $1.1$ million edges. These values give the largest logged neighborhood sizes for the exact DP experiments; no H$>2$ benchmark runs were performed.

\begin{remark}[Type-feasibility preservation]
On BioHopR, the answer type is specified by the question/benchmark metadata and is available at test time. The type-feasible subgraph keeps hop-1 edges from the topic to nodes within type-distance $1$ of the answer type and hop-2 edges from those nodes to answer-type nodes. Because every length-$\le2$ walk ending at an answer-type node is retained, $\sigma_v$ for answer-type candidates is unchanged relative to the full graph. The filter reduces computation but does not use the gold answer identity for the test instance. In an open-domain setting where the answer type is not supplied, type prediction would be an additional component whose errors would need separate evaluation or calibration.
\end{remark}

\section{Additional Figures and Tables}
\begin{figure}[h]
\centering
\includegraphics[width=0.75\textwidth]{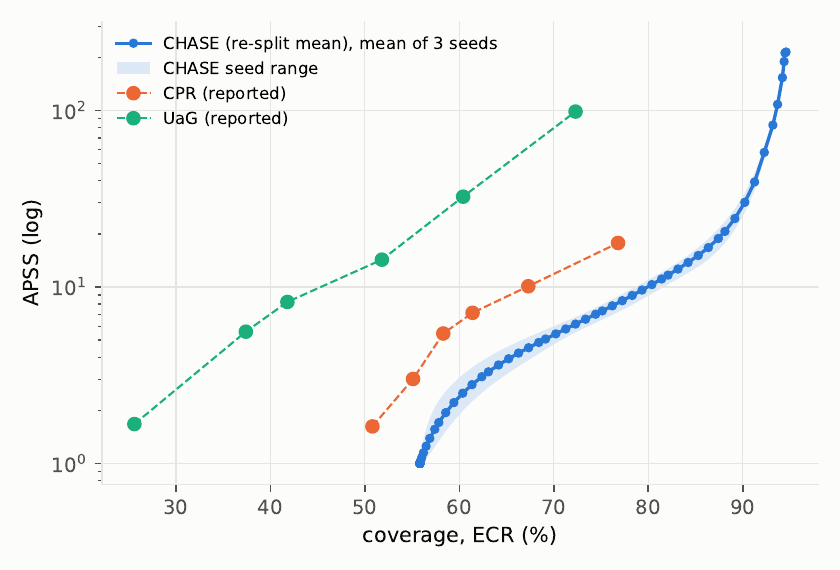}
\caption{WebQSP equal-coverage comparison to reported CPR and UaG. These comparisons are less controlled than same-scorer comparisons because reported methods use their own scorers and pipelines. APSS is on a log scale; lower is better.}
\label{fig:webqsp_reported_equal_coverage}
\end{figure}

\begin{table}[h]
\caption{Equal-coverage APSS ratios using reported CPR/UaG coverage points. Ratios below $1$ favor \method{}, but these comparisons mix scorer and pipeline differences.}
\label{tab:reported_equal}
\centering
\small
\begin{tabular}{llrrr}
\toprule
Dataset & Baseline & Cov. & CHASE & Ratio \\
\midrule
WebQSP & CPR & 76.8 & $8.36\pm0.87$ & 0.47 \\
WebQSP & CPR & 67.3 & $4.63\pm0.66$ & 0.46 \\
WebQSP & CPR & 61.4 & $2.90\pm0.64$ & 0.41 \\
WebQSP & CPR & 58.3 & $2.03\pm0.56$ & 0.37 \\
WebQSP & UaG & 72.3 & 6.29 & 0.06 \\
WebQSP & UaG & 60.4 & 2.60 & 0.08 \\
\midrule
CWQ & CPR & 76.6 & $40.89\pm4.14$ & 1.71 \\
CWQ & CPR & 68.1 & $12.48\pm1.20$ & 0.82 \\
CWQ & CPR & 58.8 & $5.87\pm0.53$ & 0.51 \\
CWQ & CPR & 50.2 & $3.42\pm0.36$ & 0.41 \\
CWQ & CPR & 42.8 & $2.15\pm0.24$ & 0.35 \\
CWQ & UaG & 42.1 & 2.06 & 0.02 \\
CWQ & UaG & 37.3 & 1.48 & 0.01 \\
\bottomrule
\end{tabular}
\end{table}

\begin{figure}[h]
\centering
\includegraphics[width=0.75\textwidth]{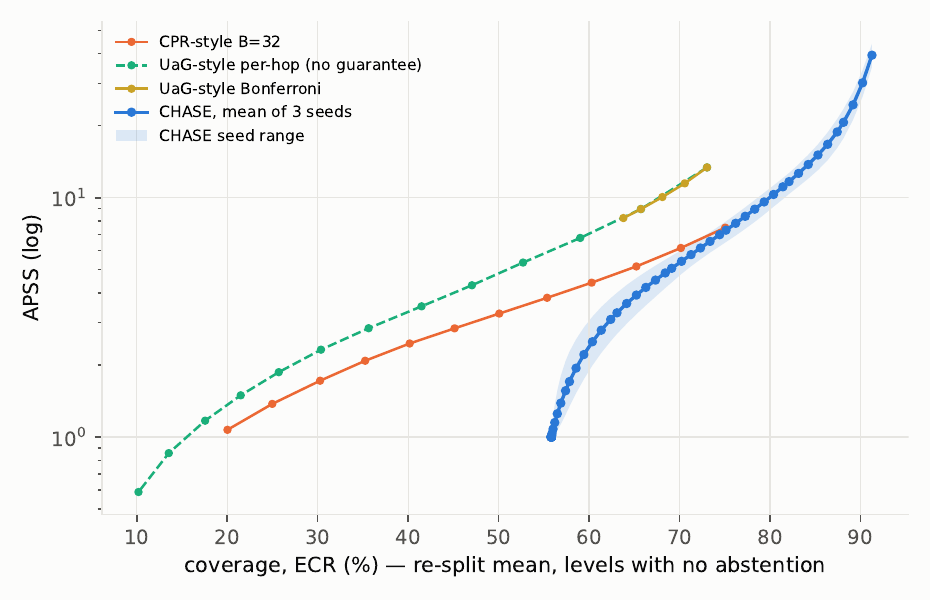}
\caption{WebQSP same-scorer comparison. All methods use the trained \method{} scorer, same subgraphs, same splits, same hop limit, and same answer-eligibility mask; only set construction changes.}
\label{fig:webqsp_same_scorer}
\end{figure}

\begin{table}[h]
\caption{Paired cluster bootstrap summary for same-scorer comparisons. Entries report significant rows after Holm correction \citep{Holm1979SimpleSequentially}; ranges are APSS ratios CHASE/baseline for significant rows.}
\label{tab:bootstrap_summary}
\centering
\small
\begin{tabular}{llll}
\toprule
Baseline & WebQSP & CWQ & BioHopR \\
\midrule
UaG per-hop & $2/2$, 0.27--0.51 & $2/2$, 0.49--0.60 & $5/5$, 0.20--0.48 \\
UaG Bonf. & $5/5$, 0.40--0.53 & abstains & abstains \\
CPR $B=128$ & $4/4$, 0.37--0.74 & $3/4$, 0.64--0.85 & $7/9$, 0.15--0.78 \\
CPR rule $B=128$ & $5/9$, 0.78--0.87 & $1/9$, 0.88 & $5/17$, 0.50--0.69 \\
CPR $B=8$ & baseline $7/11$ & none & none \\
Top-$K$ & mixed & top-$K$ $1/7$ & top-$K$ $10/17$ \\
\bottomrule
\end{tabular}
\end{table}

\begin{table}[h]
\caption{Stage 2 conformal training versus Stage 1 BCE-only training on official splits. Entries are ECR/APSS.}
\label{tab:stage2}
\centering
\small
\begin{tabular}{llrrr}
\toprule
Dataset & $\alpha$ & Stage 1 & Stage 2 & APSS change \\
\midrule
WebQSP & 0.1 & 88.6 / 37.56 & 88.8 / 22.41 & $-40\%$ \\
WebQSP & 0.2 & 77.7 / 12.37 & 78.2 / 9.08 & $-27\%$ \\
CWQ & 0.2 & 79.2 / 162.05 & 79.4 / 129.07 & $-20\%$ \\
CWQ & 0.3 & 68.5 / 20.87 & 69.2 / 14.57 & $-30\%$ \\
BioHopR & 0.05 & 93.5 / 111.93 & 93.3 / 45.75 & $-59\%$ \\
BioHopR & 0.08 & 90.4 / 41.13 & 90.7 / 18.22 & $-56\%$ \\
\bottomrule
\end{tabular}
\end{table}

\begin{figure}[h]
\centering
\includegraphics[width=0.75\textwidth]{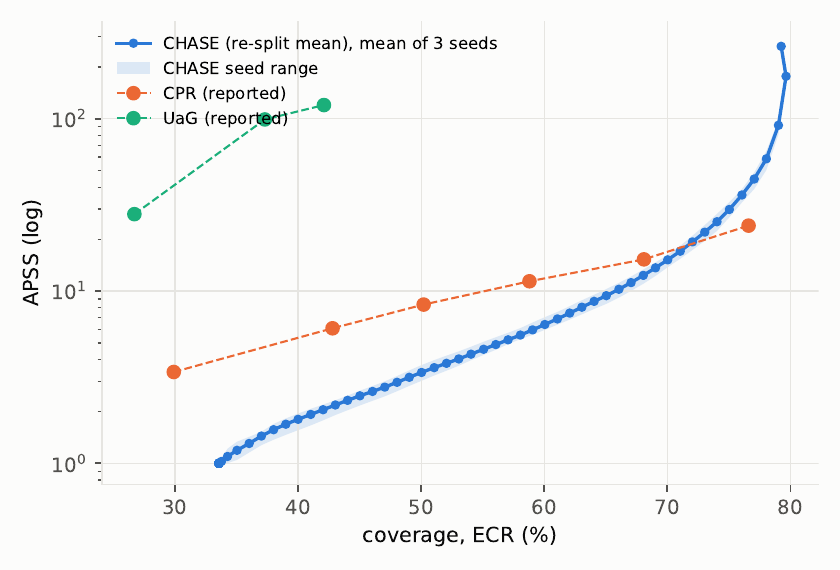}
\caption{CWQ reported equal-coverage comparison. \method{} is smaller than reported CPR at $43$--$68\%$ coverage and larger at $76.6\%$, close to the reachability ceiling.}
\label{fig:cwq_reported_equal_coverage}
\end{figure}

\begin{figure}[h]
\centering
\includegraphics[width=0.75\textwidth]{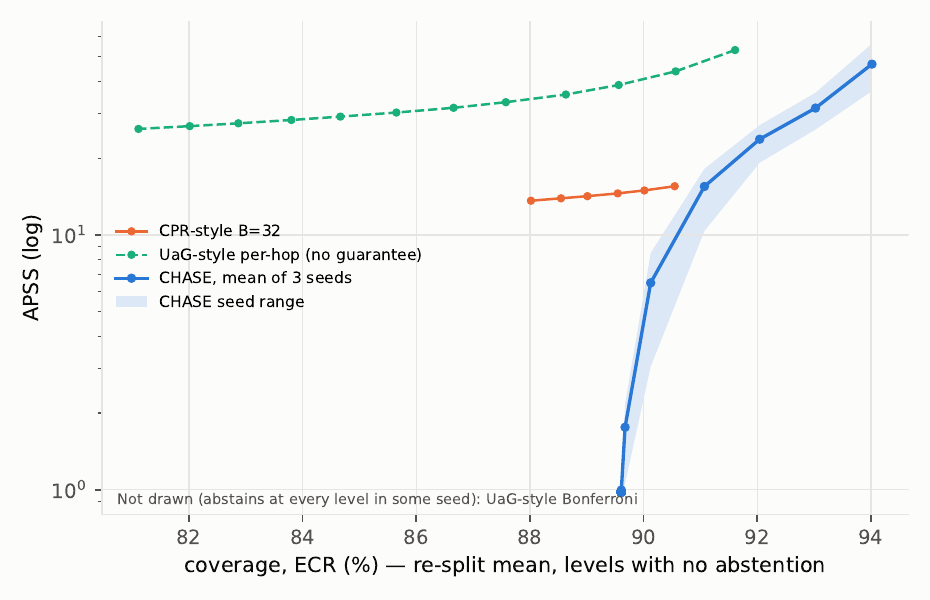}
\caption{BioHopR same-scorer comparison on the full PrimeKG setting. \method{} is below UaG-style per-hop calibration and below CPR-style $B=32$ over the beam's coverage range, then continues to higher coverage.}
\label{fig:biohopr_same_scorer}
\end{figure}

\begin{figure}[h]
\centering
\includegraphics[width=0.75\textwidth]{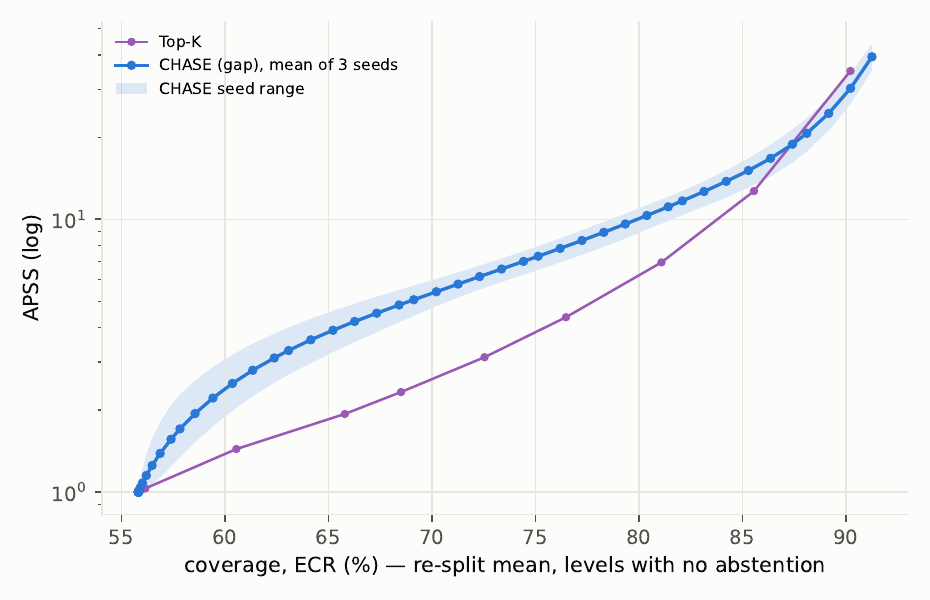}
\caption{WebQSP gap-versus-rank ablation. The rank threshold is smaller at mid coverage, while the gap threshold is smaller at high coverage.}
\label{fig:webqsp_gap_vs_rank}
\end{figure}

\FloatBarrier
\section{Full Official-Split Tables}
\label{app:full_tables}
\Cref{tab:full_webqsp,tab:full_cwq,tab:full_biohopr} report every $\alpha$ on the official splits of WebQSP, CWQ, and BioHopR, extending \cref{tab:main_results}.
\begin{table}[h]
\caption{WebQSP official split, mean $\pm$ std over three seeds.}
\label{tab:full_webqsp}
\centering
\begin{tabular}{lrrrrr}
\toprule
$\alpha$ & Target & ECR & APSS & Median & States \\
\midrule
0.05 & 95 & $93.3\pm0.1$ & $72.34\pm1.67$ & 45.3 & 86/462 \\
0.1 & 90 & $88.8\pm1.3$ & $22.41\pm5.76$ & 10.3 & 45/462 \\
0.2 & 80 & $78.2\pm1.9$ & $9.08\pm1.19$ & 3.3 & 27/462 \\
0.3 & 70 & $68.2\pm2.1$ & $4.89\pm0.22$ & 2.0 & 21/462 \\
0.4 & 60 & $57.5\pm1.8$ & $1.75\pm0.40$ & 1.0 & 18/462 \\
0.5--0.8 & 50--20 & $55.4\pm2.3$ & $1.00\pm0.00$ & 1.0 & 17/462 \\
\bottomrule
\end{tabular}
\end{table}

\begin{table}[h]
\caption{CWQ official split, mean $\pm$ std over three seeds.}
\label{tab:full_cwq}
\centering
\begin{tabular}{lrrrrr}
\toprule
$\alpha$ & Target & ECR & APSS & Median & States \\
\midrule
0.05,0.1 & 95,90 & abstain & -- & -- & -- \\
0.2 & 80 & $79.4\pm0.1$ & $129.07\pm1.83$ & 99.0 & 114/328 \\
0.3 & 70 & $69.2\pm1.0$ & $14.57\pm1.00$ & 8.3 & 35/328 \\
0.4 & 60 & $60.2\pm0.7$ & $6.73\pm0.54$ & 3.3 & 24/328 \\
0.5 & 50 & $49.8\pm1.1$ & $3.52\pm0.41$ & 2.0 & 18/328 \\
0.6 & 40 & $39.8\pm0.2$ & $1.86\pm0.21$ & 1.0 & 16/328 \\
0.7,0.8 & 30,20 & $32.9\pm0.9$ & $1.00\pm0.00$ & 1.0 & 15/328 \\
\bottomrule
\end{tabular}
\end{table}

\begin{table}[h]
\caption{BioHopR official split, mean $\pm$ std over three seeds.}
\label{tab:full_biohopr}
\centering
\begin{tabular}{lrrrrr}
\toprule
$\alpha$ & Target & ECR & APSS & Median & States \\
\midrule
0.04 & 96 & $94.8\pm0.1$ & $200.90\pm82.82$ & 41.7 & 101/116 \\
0.05 & 95 & $93.3\pm0.1$ & $45.75\pm9.90$ & 15.7 & 94/116 \\
0.06 & 94 & $92.7\pm0.2$ & $33.37\pm7.10$ & 11.7 & 92/116 \\
0.07 & 93 & $91.7\pm0.1$ & $25.80\pm3.48$ & 8.3 & 89/116 \\
0.08 & 92 & $90.7\pm0.2$ & $18.22\pm5.55$ & 5.3 & 85/116 \\
0.09 & 91 & $89.9\pm0.2$ & $9.50\pm4.65$ & 2.3 & 80/116 \\
0.10 & 90 & $89.0\pm0.4$ & $1.31\pm0.57$ & 1.0 & 77/116 \\
$\ge0.105$ & $\le89.5$ & $89.0\pm0.4$ & $0.98\pm0.00$ & 1.0 & 77/116 \\
\bottomrule
\end{tabular}
\end{table}

\FloatBarrier
\section{Coverage Validity Table}
\label{app:validity-table}
\Cref{tab:validity} compares official-split coverage for each seed with the distribution of coverage over $1{,}000$ exchangeable re-splits.
\begin{table}[h]
\caption{Official ECR by seed and re-split mean with 5--95\% band.}
\label{tab:validity}
\centering
\begin{tabular}{lllll}
\toprule
$\alpha$ & WebQSP official & WebQSP re-split & CWQ official & CWQ re-split \\
\midrule
0.1 & 89.2 / 89.7 / 87.3 & 90.2 (87.0--93.1) & abstain & abstain \\
0.2 & 76.4 / 80.2 / 78.0 & 80.4 (76.1--84.4) & 79.4 / 79.6 / 79.3 & 79.6 (78.3--80.6) \\
0.3 & 65.9 / 68.9 / 70.0 & 70.2 (65.2--75.0) & 69.5 / 70.0 / 68.1 & 70.0 (68.2--71.9) \\
0.4 & 55.5 / 59.1 / 57.9 & 60.4 (55.9--65.3) & 60.3 / 60.9 / 59.4 & 60.0 (58.0--62.0) \\
0.5 & floor & floor & 50.8 / 48.6 / 50.2 & 50.0 (48.1--51.9) \\
0.6 & floor & floor & 39.8 / 39.6 / 39.9 & 40.0 (38.0--41.9) \\
\bottomrule
\end{tabular}
\end{table}

\FloatBarrier
\section{Cost and Reach}
\label{app:cost-reach}
\Cref{tab:cost_reach} reports runtime, edges scored, and the fraction of test questions whose gold answer is reached, for \method{} and the CPR-style beams.
\begin{table}[h]
\caption{Cost and reach on test. Edges are mean edges scored per question.}
\label{tab:cost_reach}
\centering
\begin{tabular}{lrrrrrrrrr}
\toprule
Method & \multicolumn{3}{c}{WebQSP} & \multicolumn{3}{c}{CWQ} & \multicolumn{3}{c}{BioHopR} \\
\cmidrule(lr){2-4}\cmidrule(lr){5-7}\cmidrule(lr){8-10}
& ms & edges & reach & ms & edges & reach & ms & edges & reach \\
\midrule
CHASE & 7.7 & 4,572 & 95.3\% & 7.5 & 4,314 & 80.1\% & 2.0 & 5,967 & 95.5\% \\
CPR $B=8$ & 7.1 & 1,078 & 76.9\% & 7.0 & 1,854 & 52.9\% & 1.3 & 667 & 90.9\% \\
CPR $B=32$ & 7.2 & 1,671 & 86.0\% & 7.0 & 2,614 & 66.9\% & 1.4 & 1,535 & 92.5\% \\
CPR $B=128$ & 7.4 & 3,175 & 92.2\% & 7.2 & 4,040 & 76.0\% & 1.6 & 2,970 & 93.9\% \\
\bottomrule
\end{tabular}
\end{table}

\FloatBarrier
\section{Tie-breaking Ablation}
\label{app:tiebreaking}
\Cref{tab:tiebreak} compares ordering candidates by $\sigma$ alone with the (gap, stop score) order used by \method{}, at the Hit@1 floor.
\begin{table}[h]
\caption{Tie-breaking at the floor. Stop-score tie-breaking removes nodes tied with the top answer-eligible candidate under $\sigma$ alone.}
\label{tab:tiebreak}
\centering
\begin{tabular}{lrrr}
\toprule
Ordering & WebQSP & CWQ & BioHopR \\
\midrule
$\sigma$ only & APSS 1.60, ECR 56.7\% & APSS 1.48, ECR 36.5\% & APSS 4.18, ECR 89.0\% \\
(gap, stop score) & APSS 1.00, ECR 55.4\% & APSS 1.00, ECR 32.9\% & APSS 0.98, ECR 89.0\% \\
\bottomrule
\end{tabular}
\end{table}

\FloatBarrier
\section{Additional Ablations and Design Arguments}
\label{app:additional-ablations}
The gap threshold and conformal top-$K$ use the same scorer, DP, calibration splits, and candidate order, but calibrate different statistics. Re-split equal-coverage ratios CHASE/top-$K$ show that CHASE is smaller at high coverage: $0.65$ at $94\%$ and $0.94$ at $90\%$ on WebQSP, $0.60$ at $80\%$ and $0.94$ at $70\%$ on CWQ, and $0.71$--$0.95$ at $\ge94.6\%$ on BioHopR. Top-$K$ is smaller at mid coverage: $1.60$--$2.16$ at $66$--$81\%$ on WebQSP, $1.08$--$1.22$ at $45$--$61\%$ on CWQ, and $1.2$--$6.6$ at $89.6$--$94\%$ on BioHopR. Under the paired bootstrap, top-$K$'s advantage is significant at mid coverage on WebQSP and BioHopR, and on CWQ only at $44\%$ coverage. A strong ranking makes a rank threshold efficient at mid coverage; at high coverage a fixed rank is driven by hard questions, whereas the gap threshold stays question-adaptive.

Two design arguments were not run as experiments. First, type feasibility on PrimeKG is used because it preserves $\sigma$ for answer-type nodes while reducing large two-hop neighborhoods. Second, prefix-dependent path scorers such as recurrent path encoders would require path enumeration or an expanded state for every possible hidden state. On PrimeKG, two-hop neighborhoods can have p90 about $1.1$ million edges without type filtering, so enumeration would require a hard cap; any such cap would add a cap-hit failure term to the coverage statement. For a finite-history state space $\mathcal S_h$, the exact DP scales with the transitions of the expanded graph over $(v,h,\mathcal S_h)$, not only the original edges.

\end{document}